\documentclass[final,onefignum,onetabnum]{siamonline250211}

\usepackage{lipsum}
\usepackage{amsfonts}
\usepackage{graphicx}
\usepackage{epstopdf}
\usepackage{algorithmic}
\ifpdf
  \DeclareGraphicsExtensions{.eps,.pdf,.png,.jpg}
\else
  \DeclareGraphicsExtensions{.eps}
\fi

\usepackage{enumitem}
\setlist[enumerate]{leftmargin=.5in}
\setlist[itemize]{leftmargin=.5in}

\newsiamremark{remark}{Remark}
\newsiamremark{hypothesis}{Hypothesis}
\crefname{hypothesis}{Hypothesis}{Hypotheses}
\newsiamthm{claim}{Claim}
\newsiamremark{fact}{Fact}
\crefname{fact}{Fact}{Facts}

\headers{Laplacian Moment Features for Graph Learning}{S. Kanno et al.}

\title{Laplacian Moment Features for Graph Neural Networks with Applications to Telecommunications Fraud Detection}

\author{
Satoshi Kanno\thanks{Quantum Information Technology Department,
Quantum Technology Division, Product Research and Development Division,
SoftBank Corp., 1-7-1 Kaigan, Minato-ku, Tokyo 105-7529, Japan
(\email{satoshi.kanno06@g.softbank.co.jp},
\email{hiroki.goto07@g.softbank.co.jp},
\email{yoshiaki.shimada01@g.softbank.co.jp}).}
\and Hiroki Goto\footnotemark[1]
\and Yoshi-aki Shimada\footnotemark[1]
\and Adam Connolly\thanks{Quantinuum, Terrington House, 13--15 Hills Road,
Cambridge CB2 1NL, UK
(\email{adam.connolly@quantinuum.com},
\email{ahmed.bhayat@quantinuum.com},
\email{cahit.kargi@quantinuum.com},
\email{colin.krawchuk@quantinuum.com},
\email{ifan.williams@quantinuum.com},
\email{ismail.akhalwaya@quantinuum.com},
\email{pranav.kalidindi@quantinuum.com},
\email{steve.clark@quantinuum.com}).}
\and Ahmed Bhayat\footnotemark[2]
\and Cahit Karg{\i}\footnotemark[2]
\and Colin Krawchuk\footnotemark[2]
\and Ifan Williams\footnotemark[2]
\and Ismail Akhalwaya\footnotemark[2]
\and Kevin Xie\footnotemark[2]
\and Kentaro Yamamoto\thanks{Quantinuum K.K., Otemachi Financial City Grand Cube 3F, 1-9-2 Otemachi, Chiyoda-ku, Tokyo 100-0004, Japan (\email{kentaro.yamamoto@quantinuum.com}).}
\and Nikhil Khatri\footnotemark[2]
\and Pranav Kalidindi\footnotemark[2]
\and Stephen Clark\footnotemark[2]
}

\usepackage{amsopn}

\usepackage{tikz}
\usepackage{xcolor}

\definecolor{motifA}{RGB}{52,101,164}
\definecolor{motifB}{RGB}{230,126,34}
\definecolor{edgec}{RGB}{60,60,60}
\definecolor{bgc}{RGB}{150,150,150}
\definecolor{ringc}{RGB}{200,60,92}

\newcommand{\kp}{k_p}

\ifpdf
\hypersetup{
  pdftitle={An Example Article},
  pdfauthor={D. Doe, P. T. Frank, and J. E. Smith}
}
\fi

\usepackage{docmute}

\begin{document}

\maketitle

\begin{abstract}
Graph neural networks (GNNs) have achieved strong performance on graph-structured data, but standard message-passing architectures can struggle to distinguish structures with similar local neighborhoods. We introduce finite-power Laplacian moments derived from the Hodge Laplacian as multiscale, higher-order structural features for augmenting GNN representations. Unlike Betti numbers, which describe global topology, finite-power Laplacian moments retain information from low-eigenvalue spectral components and can therefore capture structural characteristics at intermediate scales. As the power increases, they converge to normalized Betti numbers, linking finite-scale spectral information with global topological invariants. From a diffusion-like perspective, the simplicial order determines the structural dimension being observed, while the power controls the observation scale. We compute these features on node-centered ego-graphs and concatenate them with conventional node features before GNN training. Experiments on stochastic block models show that Laplacian moments capture mesoscale community structure. Synthetic experiments using motifs that are indistinguishable by the one-dimensional Weisfeiler–Leman test demonstrate that the proposed features provide structural information that standard message passing cannot readily capture. On a telecommunications fraud-detection benchmark, adding Laplacian moments consistently improves GNN performance across multiple evaluation metrics. These results demonstrate that finite-power Laplacian moments are practical spectral-topological features for graph-based learning and motivate their future use in quantum-assisted feature generation for high-order and polynomially increasing scale problems.
\end{abstract}



\section{Introduction}

Graph neural networks (GNNs) have become a representative machine-learning approach for graph-structured data \cite{wu2020comprehensive,kipf2016semi}, with successful applications to molecules \cite{gilmer2017neural,schutt2017schnet,yang2019analyzing}, communication networks \cite{rusek2020routenet,suarez2022graph,liu2019agrm,10.1016/j.future.2022.07.020}, and financial transactions \cite{weber2019anti}. Many GNNs are based on message passing, in which each node aggregates information from its neighbors and repeatedly propagates the aggregated representation through multiple layers. Although this framework has demonstrated strong performance across a wide range of graph-learning tasks, it is also known to have structural limitations in expressive power. In particular, the discriminative power of many standard message-passing GNNs is bounded by the one-dimensional Weisfeiler--Leman (1-WL) test, and such GNNs may fail to distinguish graphs or substructures with similar local neighborhood patterns \cite{xu2018powerful,morris2023weisfeiler,chen2019equivalence,sato2020survey}. Providing additional structural features that capture information not sufficiently represented by local message passing is therefore a promising way to complement the expressive power of graph learning models.

Against this background, there has been growing interest in representations that capture not only local connectivity but also structures at broader scales and higher orders. Motifs \cite{monti2018motifnet,bouritsas2022improving} and positional encodings \cite{dwivedi2021graph,kreuzer2021rethinking}, for example, describe graph structure from perspectives complementary to conventional message passing. Topological data analysis (TDA) \cite{edelsbrunner2002topological,zomorodian2004computing,cohen2005stability,edelsbrunner2008persistent,otter2017roadmap,lutgehetmann2020computing} provides another framework for characterizing data through geometric and topological structures, including connected components, loops, and higher-dimensional holes; see also \cite{obayashi2022persistent,nakamura2015persistent,hiraoka2016hierarchical,moor2020topological,vandaele2021topologically,gabrielsson2020topology,hofer2017deep,adams2017persistence,bubenik2020persistence,chazal2014stochastic,kalivsnik2019tropical}. Betti numbers, which are representative topological invariants, summarize such global structures. However, their discrete and global nature can make them too coarse as structural descriptors for machine learning. Moreover, for clique complexes constructed from graphs, the number of simplices can grow combinatorially with the graph size and simplicial order, making higher-order topological quantities increasingly difficult to compute.

In this work, we focus on Laplacian moments \cite{Akhalwaya2025comparingquantum,apers2023simple} derived from the Hodge Laplacian. Let $\Delta_k$ denote the normalized $k$-th Hodge Laplacian. The $d$-th Laplacian moment is defined from the trace of $(I-\Delta_k)^d$. As $d$ increases, contributions from nonzero eigenvalues are progressively suppressed, and the moment converges to the normalized $k$-th Betti number in the limit $d\to\infty$. The central observation of this work, however, is that the finite-power regime contains useful information that is lost in this limit. At finite $d$, nonzero low-eigenvalue components still contribute to the moment, allowing it to retain spectral information beyond purely topological invariants. We therefore regard finite-power Laplacian moments not merely as intermediate quantities for approximating Betti numbers, but as structural descriptors in their own right.

This perspective also provides a multiscale interpretation of Laplacian moments. By viewing $I-\Delta_k$ as a diffusion-like propagation operator on a simplicial complex, a Laplacian moment can be interpreted as an average self-correlation after $d$ propagation steps. The power $d$ then controls the scale at which structure is observed: small $d$ primarily reflects relatively local structure, intermediate values can capture mesoscale organization, and larger $d$ incorporates correlations over broader regions. The simplicial order $k$ plays a complementary role by controlling the dimension of the observed structure. Laplacian moments thus form a two-dimensional family of structural features, parameterized by the structural dimension $k$ and the observation scale $d$.

The novelty of this work lies not in the definition of the Laplacian moment itself, but in its use as a structural representation for graph learning. Rather than treating finite-power moments only as a computational route toward topological invariants, we exploit the spectral information present before the Betti-number limit is reached. For each node, we construct a node-centered ego-graph (Section~\ref{subsec:ego-pipeline}), form its clique complex, and compute Laplacian moments over multiple simplicial orders and powers. The resulting feature vector is precomputed and concatenated with the original node features for downstream GNN learning. This design leaves the underlying message-passing architecture unchanged while providing each node with higher-order and multiscale information extracted from its surrounding graph structure.

Laplacian moments are also of interest from the perspective of quantum computation. Recent studies have explored the use of quantum computation not necessarily as the learning model itself, but as a feature generator whose outputs are supplied to classical machine-learning models \cite{schuld2019quantum,havlivcek2019supervised,huang2021power}. Quantum algorithms have also been investigated for estimating topological and spectral quantities derived from Hodge Laplacians \cite{lloyd2016quantum,gyurik2024quantum,yamauchi2025quantum,akhalwaya2024topological,Akhalwaya2025comparingquantum}. In high-order and high-power regimes, the cost of classical estimation of Laplacian moments can increase rapidly, whereas quantum algorithms may offer more favorable scaling than known classical sampling approaches \cite{Berry_TDA}. This makes Laplacian moments potential candidates for quantum-generated structural features in regimes where their classical computation becomes costly \cite{softbankquantinuum2026quantumfrontiers}. The purpose of the present work is not to demonstrate quantum advantage itself, but rather to establish, as a preceding step, whether these quantities contain structural information that is useful for machine learning.

The main contributions of this work are summarized as follows:
\begin{enumerate}
    \item \textbf{Multiscale interpretation of finite-power Laplacian moments.}
    We interpret finite-power Laplacian moments as diffusion-like structural descriptors, with the simplicial order $k$ controlling the structural dimension and the power $d$ controlling the observation scale. This provides a unified representation spanning local, mesoscale, and global topological structure.

    \item \textbf{Validation of mesoscale structural information.}
    Using stochastic block models, we show that finite-power Laplacian moments capture latent cluster structure at intermediate scales, demonstrating that useful structural information remains before the Betti-number limit is reached.

    \item \textbf{Complementing the expressive limitations of message-passing GNNs.}
    Using synthetic motifs that are indistinguishable by the 1-WL test, we demonstrate that ego-graph Laplacian moments provide structural information that standard message passing cannot readily capture.

    \item \textbf{Application to telecommunications fraud detection.}
    On a real communication-network dataset, we show that finite-power Laplacian moments capture differences between normal and fraudulent ego-graphs and improve GNN detection performance when used as additional node features for that node, concatenated with the original node features, for downstream GNN learning.
\end{enumerate}
Overall, this work positions finite-power Laplacian moments as spectral-topological structural features that bridge local graph statistics and global topological invariants. By combining multiple simplicial orders and powers on node-centered ego-graphs, the proposed representation supplies standard GNNs with higher-order and mesoscale structural information without requiring modifications to their message-passing architecture. At the same time, because these features may eventually be generated using quantum computation in computationally demanding regimes, they provide a possible connection between current classical graph learning and future quantum-assisted feature generation.

\subsection{Relation to Existing Structural and Spectral Representations}

To complement the limited structural expressiveness of standard message-passing GNNs, various approaches have been proposed that explicitly incorporate graph structure as additional features, including motif counting, Laplacian positional encoding, and random-walk structural encoding (RWSE) \cite{bouritsas2022improving,dwivedi2021graph,rampavsek2022recipe}. In particular, RWSE represents local node structures at different scales by computing return probabilities while varying the number of random-walk steps. Our approach is similar in that it also captures graph structure at multiple scales through powers of an operator. However, we construct a clique complex from a node-centered ego-graph and characterize structures involving edges, triangles, and higher-order simplices using the Hodge Laplacian, rather than relying on an ordinary vertex-level random walk.

Among spectral representations, NetLSD constructs multiscale spectral features for an entire graph using traces of the heat kernel or wave kernel of the ordinary graph Laplacian \cite{tsitsulin2018netlsd}. In contrast, our approach computes Laplacian moment from the Hodge Laplacian of an ego-graph and uses the resulting quantities as node features. The simplicial order $k$ controls the dimension of the observed structure, whereas the power $d$ controls the observation scale. Moreover, because $T_k^{(d)}$ converges to the normalized Betti number as $d \rightarrow \infty$, the representation provides a continuous connection between finite-scale spectral information and global topological invariants.

The Laplacian moment itself is not a new quantity. Previous studies have mainly considered Laplacian moments in the context of Betti-number estimation and the analysis of classical and quantum algorithms for this purpose \cite{apers2023simple,Akhalwaya2025comparingquantum}. The distinction of the present work is that, rather than focusing on convergence to the Betti-number limit, we explicitly exploit the nonzero low-eigenvalue components that remain at finite $d$ and use them as structural features for graph learning.

Simplicial neural networks and simplicial convolutional neural networks that use the Hodge Laplacian have also been proposed \cite{ebli2020simplicial,yang2022simplicial}. These approaches mainly propagate and learn signals defined on edges or higher-order simplices within the neural-network architecture. In contrast, we use the Hodge Laplacian not as part of the learning model itself, but as a structural feature generator. Laplacian moments are precomputed and appended to ordinary node features, so the architecture of the downstream message-passing GNN does not need to be modified. Thus, the main characteristic of our approach is that it represents higher-order and multiscale structures of ego-graphs as node-level structural features that can be readily incorporated into existing GNNs.

Although the above methods are closely related to our approach, a comprehensive head-to-head comparison is beyond the scope of the present study. Our primary objective is not to establish the superiority of Laplacian moments over existing structural representations, but to investigate whether finite-power Laplacian moments capture useful higher-order and mesoscale structural information and whether such information can complement standard message-passing GNNs. Accordingly, we focus on controlled experiments that examine the structural information captured by these moments and evaluate their contribution when added to an otherwise unchanged GNN architecture. A systematic comparison with alternative structural representations under matched experimental conditions remains an important direction for future work.

\section{Motivation and Definition of Laplacian Moments}

In this section, we describe the motivation behind Laplacian moments and introduce their definition. The basic idea is to relax global topological structures captured by homology into spectral quantities that are more amenable to computation. In particular, by focusing on the low-eigenvalue components of the Hodge Laplacian, we consider extracting approximate topological information without directly computing Betti numbers.

\subsection{Clique Complexes and Homology}

\begin{definition}[Clique complex and chain space]
Let $G=(V,E)$ be a simple, undirected graph.
The clique complex $X(G)$ of $G$ is defined as
the collection of all subsets of $V$ that span
complete subgraphs of $G$.
An $r$-clique in $G$ corresponds to an
$(r-1)$-simplex in $X(G)$.
Let $S_k$ denote the set of $k$-simplices in $X(G)$.
To each $k$-simplex $\sigma\in S_k$, we associate
a computational basis state $|\sigma\rangle$.
The $k$-chain space is defined as the real vector
space spanned by these states:
\[
C_k = \operatorname{span}_{\mathbb{R}}
\{|\sigma\rangle : \sigma\in S_k\}.
\]
We equip $C_k$ with the inner product for which
these basis states form an orthonormal basis.
We fix an ordering of the vertices to induce
an orientation on each simplex.
\end{definition}

\begin{definition}[Boundary operator]
For an oriented \(k\)-simplex \([v_0,\ldots,v_k]\), the boundary operator is defined as
\[
\partial_k[v_0,\ldots,v_k]
=
\sum_{i=0}^{k}
(-1)^i
[v_0,\ldots,\widehat{v_i},\ldots,v_k],
\]
and is extended linearly to \(C_k\). Here, \(\widehat{v_i}\) indicates that the vertex \(v_i\) is omitted.
The boundary operator defines the map
\[
\partial_k:C_k\rightarrow C_{k-1},
\]
and satisfies
\[
\partial_{k-1}\partial_k=0.
\]
\end{definition}

\begin{definition}[Homology and Betti numbers]
The space of $k$-chains with no boundary
is defined as
\[
Z_k=\ker\partial_k,
\]
and the space of $k$-chains that arise
as boundaries of $(k+1)$-chains is defined as
\[
B_k=\operatorname{im}\partial_{k+1}.
\]
The $k$-th homology space over $\mathbb{R}$
is then defined as the quotient vector space
\[
H_k=Z_k/B_k
=\ker\partial_k/\operatorname{im}\partial_{k+1}.
\]
The dimension of this vector space,
\[
\beta_k=\dim_{\mathbb{R}}H_k,
\]
is called the $k$-th Betti number.
\end{definition}

Betti numbers characterize global topological
structures of simplicial complexes constructed
from graphs, such as connected components,
loops, and higher-dimensional holes.
Although Betti numbers provide useful global topological information, their computation is generally difficult. In a clique complex, the number of simplices grows combinatorially with the graph size and the simplicial order. For example, in a complete \(k\)-partite graph with \(m\) vertices in each part, the number of top-dimensional simplices is
\[
|S_{k-1}|=m^k.
\]
Thus, even when the original graph is of moderate size, the dimensions of high-order chain spaces and boundary matrices can become extremely large.

This difficulty is not merely an implementation issue but also appears at the level of computational complexity. Exact computation of Betti numbers is known to be computationally difficult, with \(\#P\)-hardness results \cite{schmidhuber2023complexity}. Furthermore, determining whether a particular Betti
number of a clique complex is nonzero is
\(\mathsf{QMA}\)-hard
\cite{crichigno2024clique,grewal2026qma},
and the corresponding gapped problem is
\(\mathsf{QMA}\)-complete under a suitable
spectral-gap promise
\cite{hayakawa2026unweighted,grewal2026qma}.
It is particularly intriguing that such a seemingly classical problem is deeply connected to quantum computational complexity. This connection naturally motivates the investigation of alternative quantities that retain information about Betti numbers while potentially being more amenable to quantum computation.

\subsection{Hodge Laplacian and Quasi-Betti Numbers}

Homology admits a spectral formulation in terms of the Hodge Laplacian.
\begin{definition}[Hodge Laplacian]
The \(k\)-th Hodge Laplacian is defined as
\[
L_k
=
\partial_{k+1}\partial_{k+1}^{\dagger}
+
\partial_k^{\dagger}\partial_k.
\]
\end{definition}
By the combinatorial Hodge theorem
\cite{eckmann1944harmonische},
the following relation holds.
\begin{proposition}[Hodge Laplacian and homology]
For a finite simplicial complex with chain spaces
over $\mathbb{R}$, the $k$-th Hodge Laplacian
$L_k$ satisfies
\[
\ker L_k \simeq H_k,
\]
where the isomorphism is as real vector spaces.
\end{proposition}
Therefore, $\beta_k=\dim\ker L_k$, and the Betti
number can be interpreted as the multiplicity
of the zero eigenvalue of the Hodge Laplacian.

This formulation suggests considering not only the exact zero modes but also low-energy modes in their vicinity.

\begin{definition}[Quasi-Betti number]
Let \(\{\lambda_i\}\) denote the eigenvalues of \(L_k\), and introduce a threshold \(\lambda_0>0\). The quasi-Betti number \cite{cade2024complexity} is defined as
\[
\beta_k^{(\lambda_0)}
=
\#\{i\mid\lambda_i\leq\lambda_0\}.
\]
\end{definition}
Whereas the Betti number counts only the zero modes, the quasi-Betti number also includes low-energy, or low-eigenvalue, modes near zero. It can therefore be regarded as a spectral relaxation of the Betti number.
Furthermore, additive approximation of quasi-Betti numbers for general simplicial complexes is known to be DQC1-hard \cite{cade2024complexity}. This result indicates that estimation of the low-energy spectrum itself is naturally connected to nontrivial quantum computational complexity, suggesting the possibility that quantum computation may provide an advantage for estimating such quantities.

\subsection{From Spectral Projectors to Laplacian Moments}

The quasi-Betti number can be interpreted in terms of the spectral step function \(\mathbf{1}_{\lambda\leq\lambda_0}\) as
\[
\beta_k^{(\lambda_0)}
=
\operatorname{Tr}
\mathbf{1}_{L_k\leq\lambda_0}.
\]
However, directly implementing such a discontinuous step function with high accuracy on a quantum circuit is generally difficult.

Instead of directly implementing the step function, one can approximate the spectral filter using a polynomial that selectively enhances low-eigenvalue components.

\begin{definition}[Normalized Hodge Laplacian]
Let $\Lambda>0$ be an upper bound on the largest
eigenvalue of $L_k$.
The normalized Hodge Laplacian is defined as
\[
\Delta_k=\frac{1}{\Lambda}L_k,
\]
so that
\[
\operatorname{Spec}(\Delta_k)\subset[0,1].
\]
\end{definition}

For a simplicial complex with $n$ vertices,
the largest eigenvalue of $L_k$ is bounded
above by $n$ \cite{goldberg2002combinatorial}.
Hence, one may take $\Lambda=n$.
\begin{remark}
\label{rem:eigbound}
For completeness, we briefly explain the above
eigenvalue bound. We write $A\preceq B$ for symmetric
matrices $A,B$ when $B-A$ is positive semidefinite,
i.e.\ $x^{\dagger}(B-A)x\geq 0$ for all $x$; this is the
Loewner order, and it implies $\lambda_{\max}(A)\leq\lambda_{\max}(B)$.
Let $X$ be a simplicial complex on $n$ vertices,
and let $Y$ be the full simplicial complex on the same
vertex set (the $(n-1)$-simplex together with all of
its faces).
For $k\geq 1$, the $k$-th Hodge Laplacian of $Y$
is $nI$ on its $k$-chain space.
The $k$-chain space of $X$ is a subspace of that of
$Y$. On it, the down-Laplacian $\partial_k^{\dagger}\partial_k$
agrees with the corresponding restriction for $Y$,
whereas the up-Laplacian $\partial_{k+1}\partial_{k+1}^{\dagger}$
differs from that of $Y$ by the positive-semidefinite
operator of the $(k+1)$-simplices present in $Y$ but
absent from $X$. Removing a positive-semidefinite
summand lowers the operator in the Loewner order, so
\[
L_k(X)\preceq L_k(Y)= nI.
\]
For $k=0$, the $1$-skeleton of $Y$ is the complete
graph $K_n$, whose graph Laplacian is $nI-J$ (with $J$
the all-ones matrix), and the same monotonicity gives
\[
L_0(X)\preceq L(K_n)=nI-J\preceq nI,
\]
since $J\succeq 0$.
Therefore,
\[
\lambda_{\max}(L_k)\leq n.
\]
\end{remark}

A particularly simple polynomial filter that takes a large value for low eigenvalues and gradually suppresses higher eigenvalues is
\[
p_d(\lambda)=(1-\lambda)^d.
\]
Applying this polynomial to the spectrum of the Hodge Laplacian leads to the Laplacian moment.
\begin{definition}[Normalized Laplacian moment]
For a positive integer \(d\), the \(d\)-th normalized Laplacian moment \cite{akhalwaya2024comparing,apers2023simple} is defined as
\[
T_k^{(d)}
=
\frac{1}{\dim C_k}
\operatorname{Tr}(I-\Delta_k)^d.
\]
\end{definition}
Let \(\{\lambda_i\}\) denote the eigenvalues of the normalized Hodge Laplacian \(\Delta_k\). Then
\[
T_k^{(d)}
=
\frac{\beta_k}{\dim C_k}+\frac{1}{\dim C_k}
\sum_{\lambda_i>0}(1-\lambda_i)^d.
\]
From this definition, the following relation between the Laplacian moment and the Betti number follows.

\begin{proposition}[Betti-number limit]
For the normalized Laplacian moment \(T_k^{(d)}\),
\[
\lim_{d\rightarrow\infty}
T_k^{(d)}
=
\frac{\beta_k}{\dim C_k}.
\]
\end{proposition}

\begin{proof}
For a zero eigenvalue, $(1-\lambda_i)^d=1$.
On the other hand, for any nonzero eigenvalue $0<\lambda_i\leq1$,
we have
\[
(1-\lambda_i)^d\longrightarrow0
\qquad
(d\rightarrow\infty).
\]
By Hodge theory, the multiplicity of the zero eigenvalue is \(\beta_k\).
\end{proof}

Thus, in the limit of infinitely large \(d\), the Laplacian moment coincides with the normalized Betti number. For finite \(d\), however, it retains not only the zero modes but also nearby low-eigenvalue modes with continuously decaying weights.
In this sense, the Laplacian moment is a polynomial spectral relaxation that converges to the Betti number, while for finite \(d\) it contains information about the low-energy spectrum in a manner analogous to the quasi-Betti number.

\section{Properties of Laplacian-Moment Features}

In the previous section, we introduced Laplacian moments as a polynomial relaxation of the spectrum of the Hodge Laplacian and showed that they converge to normalized Betti numbers in the limit \(d\to\infty\). For machine-learning applications, however, Laplacian moments at finite \(d\) are of particular importance. At finite \(d\), contributions from nonzero low-eigenvalue components are retained in addition to the zero modes, preserving structural information that is lost in purely topological invariants. In this section, we interpret finite-power Laplacian moments from the perspective of diffusion-like propagation and discuss their properties as multiscale features that describe structures between local graph information and global topology.

\subsection{Diffusion-Like Interpretation of Laplacian Moments}

Define
\[
M_k = I-\Delta_k.
\]
Then the Laplacian moment of simplicial order \(k\) and power \(d\) can be written as
\begin{equation}
    T_k^{(d)}
    =
    \frac{1}{\dim C_k}
    \operatorname{Tr} M_k^d.
    \label{eq:lm}
\end{equation}
Since the normalization ensures that
\(\operatorname{Spec}(\Delta_k)\subset[0,1]\), we also have
\(\operatorname{Spec}(M_k)\subset[0,1]\).

\begin{proposition}[Propagation scale controlled by \(d\)]
Let two \(k\)-simplices \(\sigma\) and \(\tau\) be adjacent whenever
\(\langle \sigma|M_k|\tau\rangle\neq 0\), and let
\(\operatorname{dist}_k(\sigma,\tau)\) denote the distance induced by
this adjacency relation. Then
\[
\operatorname{dist}_k(\sigma,\tau)>d
\quad\Longrightarrow\quad
\langle \sigma|M_k^d|\tau\rangle=0.
\]
\end{proposition}

\begin{proof}
Expanding the matrix product gives
\[
\langle \sigma|M_k^d|\tau\rangle
=
\sum_{\sigma_1,\ldots,\sigma_{d-1}}
\langle \sigma|M_k|\sigma_1\rangle
\cdots
\langle \sigma_{d-1}|M_k|\tau\rangle.
\]
A nonzero term therefore requires a path from \(\sigma\) to \(\tau\)
of at most \(d\) steps, which proves the claim.
\end{proof}

The operator \(M_k = I - \Delta_k\) is the explicit Euler step of the heat equation 
$\partial_t u = -\Delta_k u$ at $t=1$: expanding the heat kernel $e^{-t\Delta_k} = I - t\Delta_k + \frac{1}{2}t^2 \Delta_k^2 - \cdots$ to first order in t and setting $t=1$ gives $I - \Delta_k$. Consequently $M_k^d$ effects diffusion over d such time steps.
The proposition shows that increasing \(d\) allows information to
propagate through increasingly longer sequences of adjacent
\(k\)-simplices. In particular, for a \(k\)-simplex \(\sigma\),
\[
\langle \sigma|M_k^d|\sigma\rangle
\]
measures the self-correlation of a state originating from \(\sigma\)
after \(d\) propagation steps. Hence,
\[
T_k^{(d)}
=
\frac{1}{\dim C_k}
\sum_{\sigma\in S_k}
\langle \sigma|M_k^d|\sigma\rangle
\]
can be interpreted as the average \(d\)-step self-correlation over all
\(k\)-simplices.
Here the simplicial order \(k\) selects the dimension of the structures on
which this diffusion takes place: \(k=0\) corresponds to diffusion over
vertices mediated by edges, whereas higher values of \(k\) probe relations
among edges, triangles, and higher-dimensional simplices.

The same role of \(d\) is also visible spectrally. If
\(\lambda\in[0,1]\) is an eigenvalue of \(\Delta_k\), its contribution
is weighted by
\[
(1-\lambda)^d.
\]
Thus, increasing \(d\) increasingly suppresses high-eigenvalue
components while retaining low-eigenvalue components. For small
\(\lambda\),
\[
(1-\lambda)^d \approx e^{-d\lambda},
\]
so \(d\) plays a role analogous to diffusion time.

These observations motivate interpreting \(d\) as an observation-scale
parameter. Conceptually,
\[
\text{finite }d
\;\longrightarrow\;
\text{finite-scale structural information},
\qquad
d\to\infty
\;\longrightarrow\;
\text{global topology}.
\]
Whether finite values of \(d\) reveal mesoscale organization in a
particular graph depends on its structure; this will be examined
numerically using stochastic block models below.

\subsection{Multiscale Feature Representation over \(k\) and \(d\)}

In practical machine-learning applications, we do not use a single \(T_k^{(d)}\), but construct a feature vector by combining multiple simplicial orders \(k\) and powers \(d\). For a graph \(G\), we define
\begin{align}
    \Phi(G)
    =
    \left(
    T_0^{(1)},\ldots,T_0^{(D)},
    T_1^{(1)},\ldots,T_1^{(D)},
    \ldots,
    T_K^{(1)},\ldots,T_K^{(D)}
    \right),
\end{align}
where \(K\) is the maximum simplicial order and \(D\) is the maximum power.

As established in the previous subsection, \(k\) selects the structural dimension and \(d\) the observation scale, so \(\Phi(G)\) forms a two-dimensional family parameterized by
\[
k:\ \text{structural dimension},
\qquad
d:\ \text{observation scale}.
\]
By combining multiple values of \(k\) and \(d\), graph structure can be explored simultaneously across different structural dimensions and spatial scales.

Importantly, larger \(d\) is not always better. Although the limit \(d\to\infty\) yields the normalized Betti number, the nonzero low-eigenvalue components contained at finite \(d\) are lost in this limit. Therefore, for machine-learning applications, it is meaningful to use multiple finite values of \(d\) rather than a single large value.

\subsection{Validation with Stochastic Block Models}

To examine whether finite-\(d\) Laplacian moments actually capture mesoscale structure, we perform numerical experiments using stochastic block models (SBMs). Each vertex \(i\) is assigned a latent cluster label $z_i\in\{1,\ldots,q\}$,
and the edge probability is defined as
\[
P(A_{ij}=1)
=
\begin{cases}
p_{\mathrm{in}}, & z_i=z_j,\\
p_{\mathrm{out}}, & z_i\neq z_j,
\end{cases}
\]
where \(q\) is the number of latent clusters, and \(p_{\mathrm{in}}\) and \(p_{\mathrm{out}}\) are the intra-cluster and inter-cluster connection probabilities, respectively.
Graphs generated from an SBM exhibit local randomness, while statistical structure determined by the latent clusters remains at an intermediate scale. They therefore provide a simple model for examining whether finite-\(d\) Laplacian moments can capture mesoscale structure.

\begin{figure}[t]
\centering
\includegraphics[width=\textwidth]{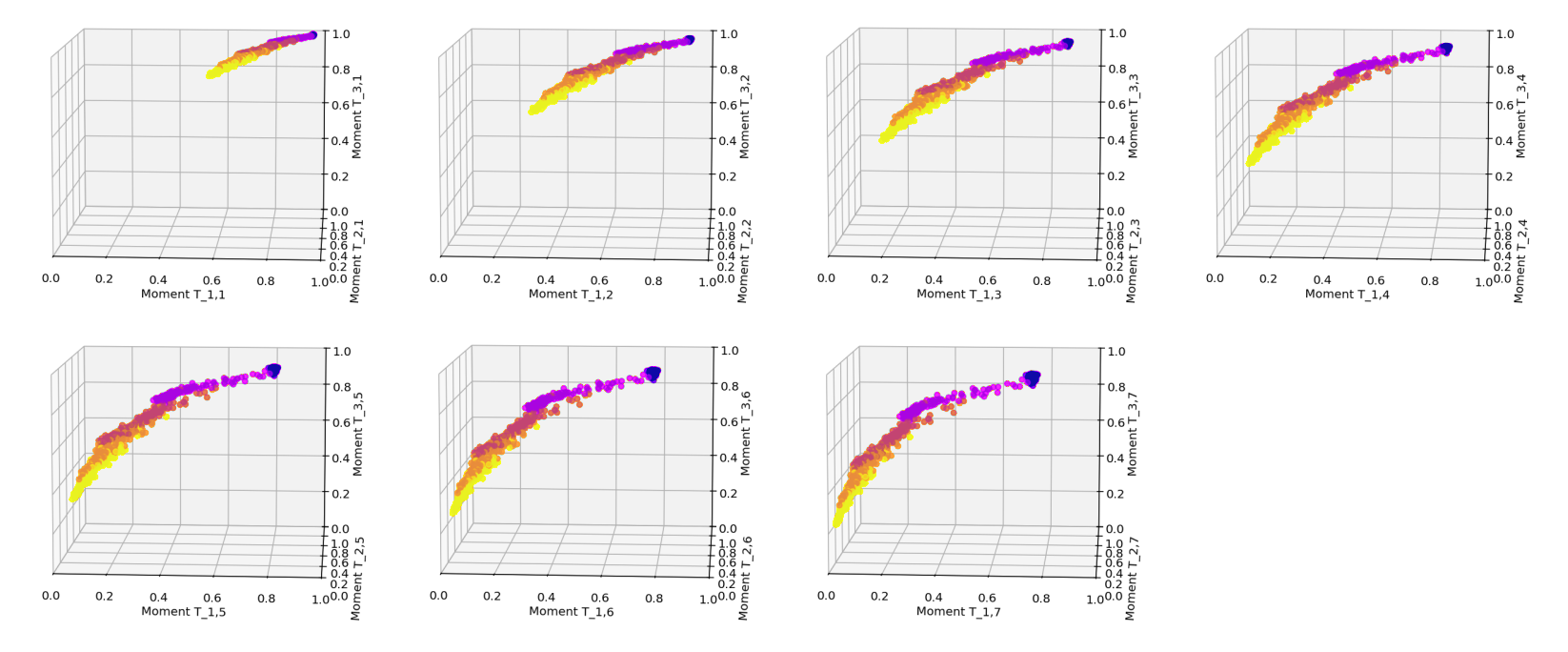}
\caption{
Distribution of Laplacian-moment features for graphs generated from stochastic block models.
Each panel corresponds to \(d=1,\ldots,7\), and each point represents one generated graph.
The axes are \((T_1^{(d)},T_2^{(d)},T_3^{(d)})\), and the color indicates the latent number of clusters \(q\).
As \(d\) increases, the mesoscale cluster structure becomes more visible in the Laplacian-moment feature space.
}
\label{fig:sbm_laplacian_moments}
\end{figure}

For each generated graph \(G\), we compute
\[
\Phi_d(G)
=
\left(
T_1^{(d)},
T_2^{(d)},
T_3^{(d)}
\right)
\]
for each power \(d\). This vector simultaneously contains information from different structural dimensions associated with edges, triangles, and higher-order simplices.
Figure~\ref{fig:sbm_laplacian_moments} shows the distribution of \(\Phi_d(G)\) for \(d=1,\ldots,7\). Each point corresponds to a graph generated from the SBM, and the color represents the latent number of clusters \(q\). The three axes correspond to
\[
T_1^{(d)},\quad
T_2^{(d)},\quad
T_3^{(d)}.
\]
For small \(d\), the generated graphs are distributed within a relatively narrow region, and differences associated with the latent number of clusters are not clearly visible. As \(d\) increases, however, the distribution in the Laplacian-moment feature space changes, and differences in the latent number of clusters become more apparent. This trend is expected to reverse as $d\to \infty$, where every moment converges to the normalised Betti number of the ego-graph and graphs with equal Betti numbers become indistinguishable again; the separation is therefore greatest at finite
powers.This result indicates that increasing the observation scale \(d\) allows correlations originating from the cluster structure at intermediate scales to be reflected in the feature representation, rather than only local connectivity information.
Furthermore, \(T_1^{(d)}\), \(T_2^{(d)}\), and \(T_3^{(d)}\) reflect structures at different simplicial orders. Combining them therefore provides a multidimensional structural representation that cannot be obtained from a single scalar quantity. The separation observed in Figure~\ref{fig:sbm_laplacian_moments} suggests that Laplacian moments are useful not as a single topological quantity, but as multiscale structural features that exploit both \(k\) and \(d\).

These results show that finite-power Laplacian moments retain mesoscale structural information lying between local graph structure and global topological invariants. In particular, for graphs such as SBMs that are locally random but retain statistical order at intermediate scales, Laplacian moments can represent these structural differences in the feature space.

\section{Laplacian-Moment Features for Graph Neural Networks}

Having established Laplacian moments as multiscale structural features, we now describe how to incorporate them into graph neural networks (GNNs), and show that they can complement structures that are difficult for standard message-passing GNNs to distinguish.

\subsection{Ego-Graph-Based Feature Pipeline}
\label{subsec:ego-pipeline}

Let $G=(V,E)$ be a graph, and assume that each node \(v\in V\) has an initial feature vector \(x_v\). For a radius \(r\), define the \(r\)-hop neighborhood of \(v\) by
\[
N_r(v)=\{u\in V \mid \mathrm{dist}_G(u,v)\leq r\}.
\]
The induced subgraph
\[
G_v^{(r)}=G[N_r(v)]
\]
is called the \(r\)-hop ego-graph of node \(v\).

From this ego-graph, we construct the clique complex and compute the Laplacian moment
\begin{align}
    \label{eq:ego_lm}
    T_{k,v}^{(d)}
    =
    \frac{1}{\dim C_k(G_v^{(r)})}
    \mathrm{Tr}\left(I-\Delta_k(G_v^{(r)})\right)^d
\end{align}
for each simplicial order \(k\) and power \(d\). Here, \(\Delta_k(G_v^{(r)})\) denotes the normalized \(k\)-th Hodge Laplacian on the clique complex constructed from the ego-graph.

We then define the Laplacian-moment feature vector of node \(v\) as
\[
\phi_v
=
\left\{
T_{k,v}^{(d)}
\right\}_{0\leq k\leq K,\;1\leq d\leq D}.
\]
This feature vector is concatenated with the original node feature as
\[
\tilde{x}_v=x_v\oplus \phi_v,
\]
and used as input to the GNN.

A standard message-passing GNN can be written as $h_v^{(0)}=\tilde{x}_v$
and
\[
h_v^{(\ell+1)}
=
\mathrm{UPDATE}^{(\ell)}
\left(
h_v^{(\ell)},
\mathrm{AGG}^{(\ell)}
\left(
\{h_u^{(\ell)}\mid u\in N(v)\}
\right)
\right).
\]
In this formulation, the Laplacian-moment features are precomputed and concatenated with the original node features to form the initial node representation used by the GNN.

This design gives a clear division of roles between quantum computation and classical machine learning. Quantum computation is responsible for extracting high-order and multiscale structural features from ego-graphs, while the classical GNN performs learning and inference. Thus, the proposed method uses a quantum computer not as a learner itself, but as a feature generator that enhances a classical GNN.

\subsection{Expressive Limitations of GNNs and Laplacian Moments}

The expressive power of many standard message-passing GNNs is bounded by the one-dimensional Weisfeiler--Leman test\cite{weisfeiler1968reduction}, or 1-WL test.
The 1-WL test iteratively refines a color assigned to each node based on its current color and the multiset of colors of its neighboring nodes. Two graphs are said to be 1-WL-indistinguishable if their multisets of node colors remain identical throughout the refinement process.
Therefore, graph structures that cannot be distinguished by 1-WL are also indistinguishable to standard message-passing GNNs (see \cite{xu2018powerful}).

This limitation arises from the fact that GNNs are based on local neighborhood aggregation. Hence, when two structures look identical from the viewpoint of local aggregation but differ globally or in higher-order structure, it is useful to provide additional structural features externally.

Laplacian moments serve this purpose. Since they are based on the spectrum of the Hodge Laplacian on ego-graphs, they reflect not only local degrees and neighborhood patterns, but also diffusion correlations and higher-order structures on the associated clique complex.
Laplacian moments therefore supply GNNs with structural information that the 1-WL test cannot access: the Hodge Laplacian spectrum of the ego-graph clique complex captures mesoscale and higher-order connectivity patterns invisible to local neighbourhood aggregation.

\subsection{Validation with Synthetic Data}

To verify that Laplacian-moment features can complement the expressive power of GNNs, we consider a synthetic classification task based on structures that are indistinguishable by 1-WL.

\begin{figure}[tbp]
\centering
\includegraphics[width=0.5\textwidth]{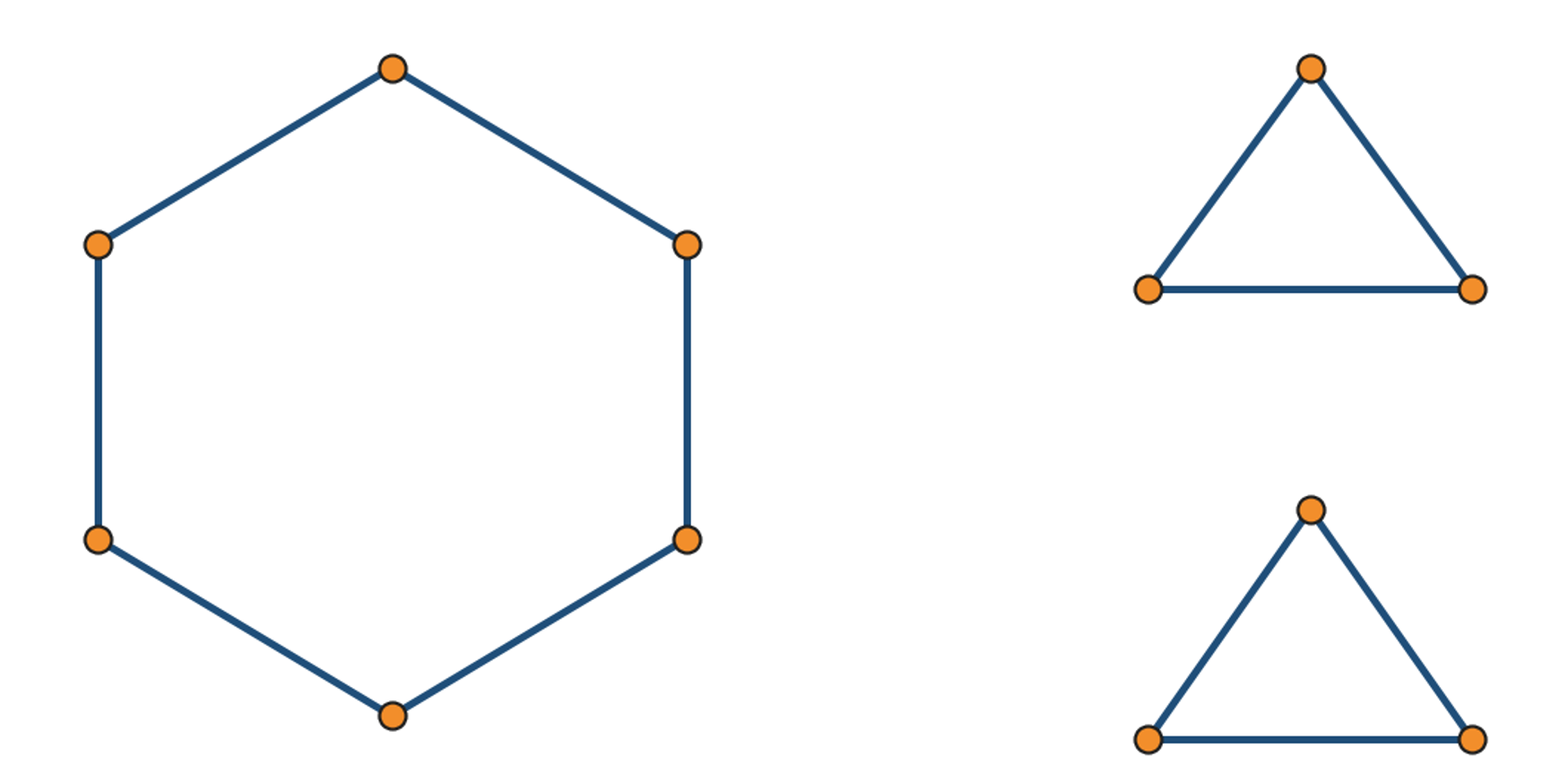}
\caption{
Two basic structures that are indistinguishable by 1-WL.
The left graph is the six-cycle \(\mathrm{Circulant}(6,\{1\})\), and the right graph is the disjoint union of two \(3\)-cliques.
}
\label{fig:wl_indistinguishable_base}
\end{figure}
\begin{figure}[tbp]
\centering
\includegraphics[width=0.6\textwidth]{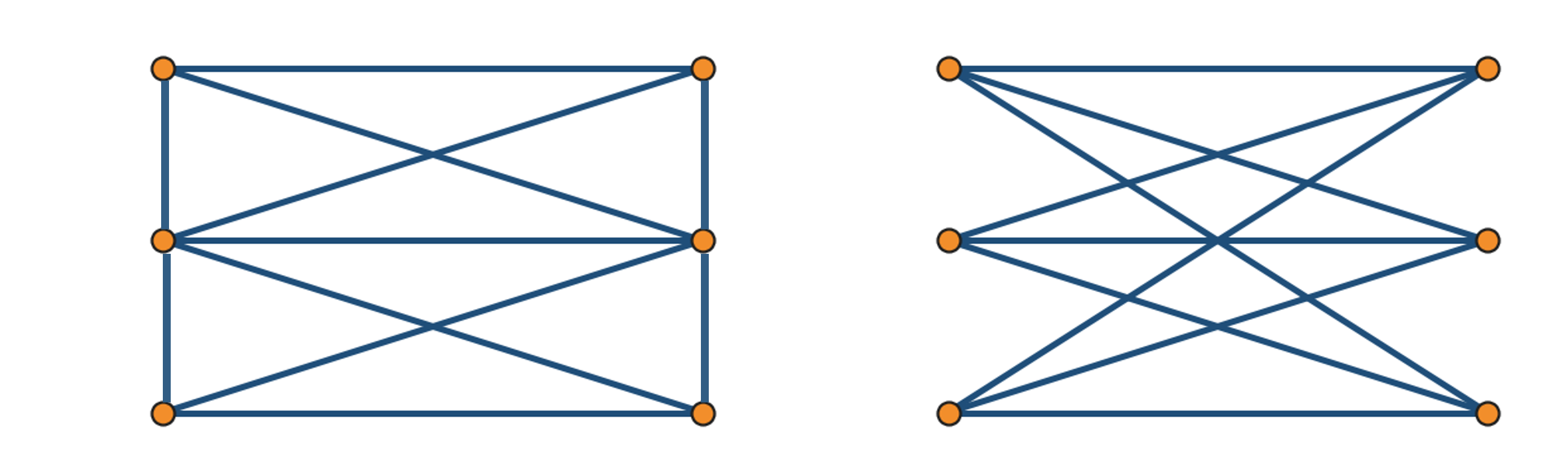}
\caption{
Complement graphs of the structures in Figure~\ref{fig:wl_indistinguishable_base}.
Taking complements preserves WL-indistinguishability while emphasizing differences in higher-order structures on the clique complex.
}
\label{fig:wl_indistinguishable_complement}
\end{figure}

As shown in Figure~\ref{fig:wl_indistinguishable_base}, we first consider the cycle graph on six vertices, $\mathrm{Circulant}(6,\{1\})$ and the disjoint union of two triangles, namely two \(3\)-cliques. These are representative examples that cannot be distinguished by 1-WL, since each node has the same local degree pattern. However, they are topologically different: the former has one loop, while the latter has two connected components.

However, these two graphs can already be distinguished by low-order topological quantities. To construct a setting in which higher-order Laplacian moments become relevant, we instead consider their complement graphs, as shown in Figure~\ref{fig:wl_indistinguishable_complement}.
Taking complements preserves WL-indistinguishability -- since 1-WL can simulate complement edges via its coloring procedure -- while creating differences in higher-order structure through
the introduction of edges where none existed before, thereby generating new cliques.
In particular, the complement of the disjoint union of two \(3\)-cliques is the complete bipartite graph \(K_{3,3}\), which contains nontrivial cycle structure. Such structural differences are difficult to capture by local neighborhood aggregation alone, but they are reflected in the spectrum of the Hodge Laplacian.

\begin{center}
\begin{figure}[H]\centering
\input{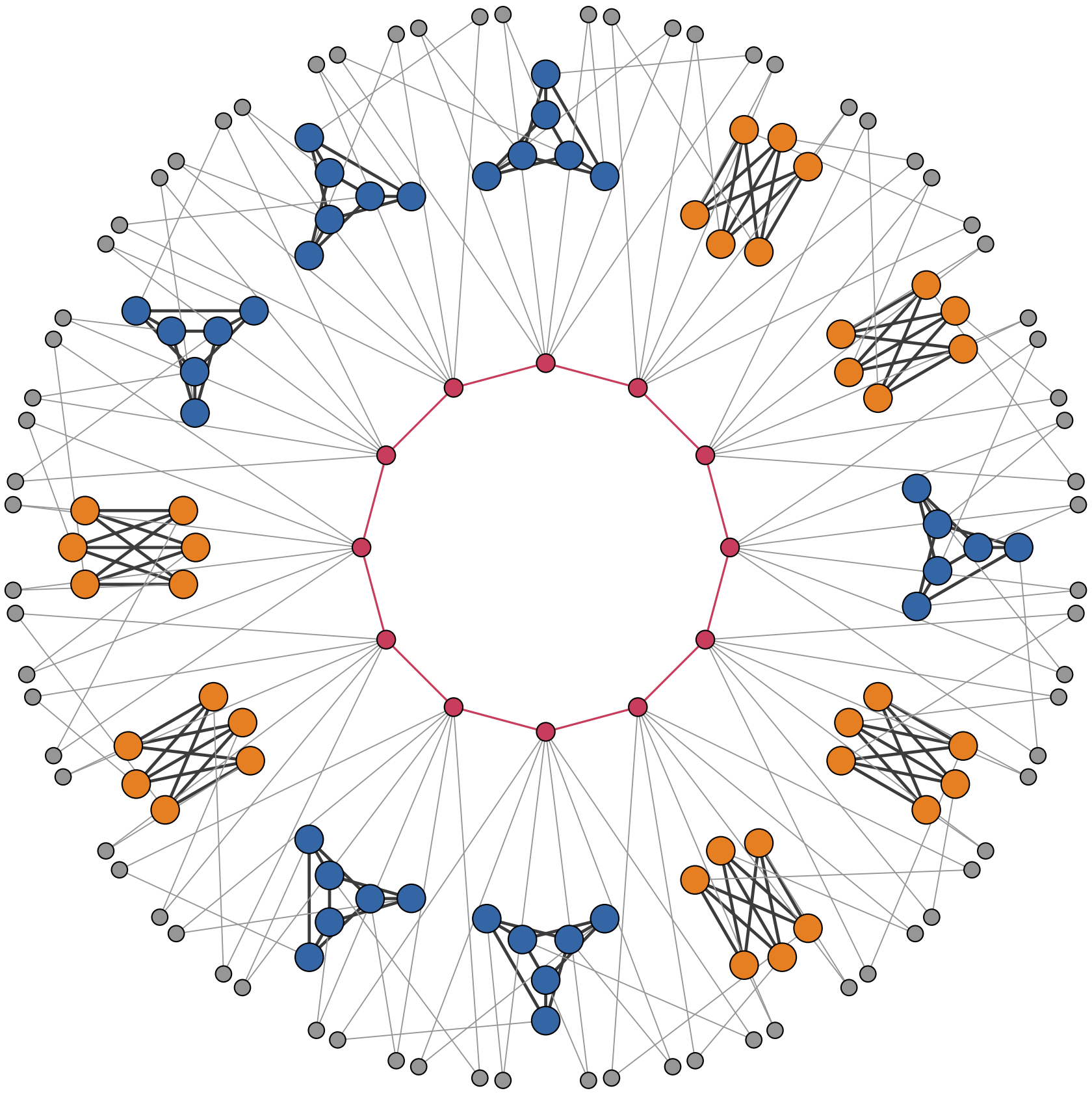}
\caption{The synthetic dataset's background graph (shown with $J=12$ motif
copies). Class-$A$ motif copies (blue) and class-$B$ copies (orange) are
interleaved in any order around a single ring --- here a random arrangement. Every
motif vertex carries one pendant leaf (grey); each copy's leaves join a single ring
node, and the ring nodes form a cycle (red). Motif nodes are coloured by their
class label; leaf and ring nodes are unlabelled. The construction is a single
connected graph, and is $1$-WL-blind: colour refinement marks every motif vertex
identically, so a message-passing GNN with identical node inputs cannot separate
the classes.}
\label{fig:ring_embedding}
\end{figure}
\end{center}

We use these two types of complement-graph structures as motifs corresponding
to different classes, and embed them into a background graph built as follows. Take
a single cycle of $J$ \emph{ring nodes} $w_1,\dots,w_J$; to each ring node attach
one motif copy --- the class of the copy (prism or $K_{3,3}$) is assigned as the
copies are placed around the ring, and the two classes are interleaved --- and give
every motif vertex one pendant leaf, all leaves of a copy joining that copy's ring
node. The result is a single connected graph. Motif nodes carry the class label;
ring nodes and pendant leaves are unlabelled. One motif is assigned to the fraud
class and the other to the normal class. The label of each node is the class of the unique motif contained in its
surrounding ego-graph: the class labels are attached to construction sites and thus
travel with the graphs (\emph{supervised} synthetic training data), not to
independent labels --- there is no post-hoc filtering because a label is assigned
before training and is a function of the full underlying graph.
Figure~\ref{fig:ring_embedding} shows the resulting background graph.

For the numerical experiments, we construct a single connected graph containing \(J=16\) motif copies, with eight copies from each class. The resulting graph consists of 208 vertices: 96 labeled motif vertices, 96 pendant leaves, and 16 ring vertices. We use an ego-graph radius of \(r=3\), which captures the complete motif, its pendant leaves, and the corresponding ring vertex without including neighboring motif copies. We also verify that the two motif classes remain indistinguishable under 1-WL color refinement for depths from 0 to 8, for both alternating and randomly permuted class arrangements.

In this setting, a standard message-passing GNN cannot distinguish the two
motifs. Therefore, without Laplacian-moment features, the classification accuracy
remains at random guessing. When the full machine-learning pipeline is applied to
this synthetic dataset, the classification accuracy without Laplacian-moment
features is exactly \(50\%\) on the class-balanced test split --- guaranteed by the
construction rather than merely observed: because the ring embedding is
$1$-WL-blind, a message-passing GNN with identical node inputs issues a single
shared prediction for all nodes, and on a test half with exactly equal class counts
that shared prediction scores exactly one-half, with zero variance across random
initialisations. This is directly comparable to random guessing in a binary
classification task, and confirms that a standard GNN cannot effectively
distinguish motifs that are indistinguishable by 1-WL.

In contrast, when we compute
\[
\phi_v
=
\left\{
T_{k,v}^{(d)}
\right\}_{k,d}
\]
on the ego-graph of each node and add it to the GNN input, the two motifs become distinguishable. In fact, with Laplacian-moment features, the classification accuracy reaches
\(100\%\), achieving perfect classification --- and the accuracy rises
monotonically with the order and power of the features supplied. From the lowest
order-$0$ powers alone ($d=1,2$) the model already reaches \(94.75\%\); at order
$0$ with powers $d\ge 3$, and at order $1$ from the first power onward, it reaches
exactly \(100\%\). Higher-order and higher-power Laplacian moments thus carry
progressively more of the structural information that message passing cannot
access. This result shows that the higher-order structural differences induced by the complement operation are reflected in the spectrum of the Hodge Laplacian, and hence in the Laplacian moments.

This experiment shows that Laplacian moments are not merely additional numerical features. Rather, they provide structural information that standard GNNs cannot easily capture through local aggregation alone. In particular, when the information required for classification is shifted to higher simplicial orders \(k\) or higher powers \(d\), high-order and high-power Laplacian moments become essential.

\section{Real-Data Validation on telecommunications fraud detection}

In the previous section, we used synthetic data to show that Laplacian-moment features can complement the expressive power of standard message-passing GNNs
\cite{liu2019agrm,10.1016/j.future.2022.07.020,hu2024gat,yang2025improve,tong2025gdfgat}.
In this section, we apply the proposed method to a more realistic task: telecommunications fraud detection.

In telecommunications fraud detection, fraudulent users may behave similarly to normal users with respect to simple local features such as degree or centrality in order to avoid detection.
At the same time, fraudulent activities often require specific connection patterns or role structures among multiple nodes, and such traces may appear as mesoscale structures inside ego-graphs.
The purpose of this section is to examine whether finite-power Laplacian moments can capture such structural differences and improve the performance of GNN-based IRSF detection.

\subsection{Dataset and Task Setting}

We consider a fraud detection dataset on a communication network.
In this work, we use the publicly available TF-Dataset release of the BUPT telecommunications fraud dataset
\cite{liu2019agrm,hu2024gat},
which has been used as a benchmark dataset for fraud detection in telecommunications networks.
The dataset files used in our experiments are \texttt{TF.edgelist},
\texttt{TF.features}, and \texttt{TF.labels}\footnote{\url{https://github.com/khznxn/TF-Dataset}}.
The graph is denoted by $G=(V,E)$, where nodes represent users or accounts and edges represent communication relationships.
Each node \(v\in V\) is assigned a binary label $y_v \in \{0,1\}$, where \(y_v=1\) denotes fraud and \(y_v=0\) denotes normal.
The task is formulated as node classification on the communication graph.

The graph used in the experiments consists of 74,169 nodes and 173,303 edges.
For each node, we use the 39-dimensional node features provided in the BUPT dataset.
No feature selection or feature dropping is applied in the present experiments, and all 39 features are retained.
Node features are available for 70,111 nodes.
For the remaining 4,058 nodes for which the feature vectors are unavailable, a 39-dimensional zero vector is assigned in the implementation.
Labels are available for all 74,169 nodes.
The original labels are converted into a binary classification problem by treating nodes with label 1 as the positive, or fraud, class and all other nodes as the negative, or normal, class.
After this conversion, 3,398 nodes belong to the fraud class.

For each node \(v\), we construct an \(r\)-hop ego-graph
\[
G_v^{(r)}=G[N_r(v)].
\]
In the present experiment, we use $r=2$, and construct a 2-hop ego-graph for each node.

We then compute Laplacian moments on each ego-graph as eq.(\ref{eq:ego_lm}).
In the experiments, we use the simplicial orders $k=1,2$ and compute the Laplacian moments for $d=1,\ldots,35$ for each order.
Therefore, 35 moments are obtained for \(k=1\) and another 35 moments for \(k=2\), resulting in a total of 70 finite-power Laplacian-moment features for each node.

The graph considered in this experiment is relatively sparse, and the Laplacian moments used here can be computed exactly by classical computation.
Therefore, the purpose of this section is not to demonstrate quantum advantage itself, but rather to verify that Laplacian moments, which are naturally implementable on quantum computers, are useful machine-learning features on real data.

In the implementation, a clique complex is constructed from each 2-hop ego-graph, and the corresponding Hodge Laplacians are formed using boundary matrices.
Let \(n_v\) denote the number of vertices in the ego-graph of node \(v\).
In the implementation, we construct
\[
H_k
=
I-\frac{L_k}{n_v},
\]
and evaluate each trace moment from the full eigenspectrum of \(H_k\).
Specifically, if \(\{\mu_i\}\) are the eigenvalues of \(H_k\), the moment at power \(d\) is evaluated as the average of \(\mu_i^d\).
Thus, the Laplacian moments used in this real-data experiment are obtained by exact classical eigendecomposition rather than by Monte Carlo sampling.

To control the computational cost of dense eigendecomposition, we impose an upper limit of 10,000 on the number of simplices involved in the computation.
If the required simplices do not exist, or if the number of simplices exceeds this limit, the Laplacian-moment features for the corresponding simplicial order are filled with zeros and an additional validity mask is attached.
Consequently, the LM-related feature vector consists of the 70 Laplacian-moment features together with two mask flags corresponding to \(k=1\) and \(k=2\), resulting in a total dimensionality of 72.

The dataset is split into training, validation, and test sets using the ratios
\[
75\%,\qquad 10\%,\qquad 15\%,
\]
respectively.
To reduce dependence on a particular data split or model initialization, the GNN experiments described below are repeated using ten random seeds.
Specifically, we use the seeds
\[
42,43,\ldots,51,
\]
and independently train and evaluate a model for each seed.

\subsection{Limitations of Centrality Measures and Betti Numbers}

\begin{figure}[t]
\centering
\includegraphics[width=0.95\textwidth]{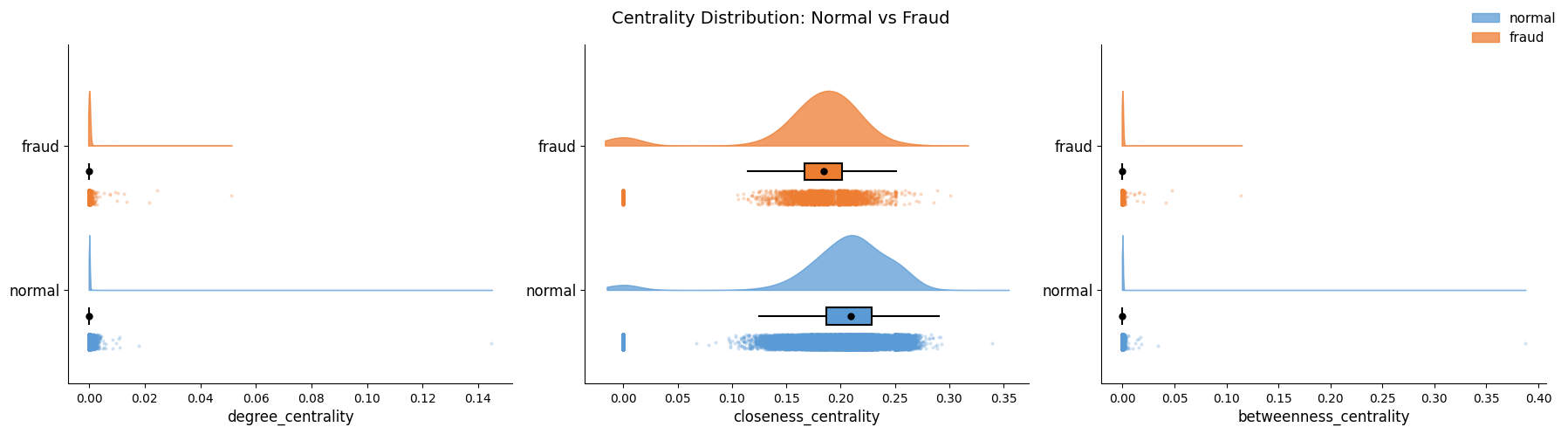}
\caption{
Distributions of centrality measures for normal and fraudulent nodes.
Degree centrality, closeness centrality, and betweenness centrality largely overlap between the two classes, indicating that simple local or centrality-based features are insufficient for separating fraudulent nodes.
}
\label{fig:centrality}
\end{figure}

We first examine whether the difference between normal and fraudulent nodes appears in simple existing graph features.
Figure~\ref{fig:centrality} shows the distributions of degree centrality, closeness centrality, and betweenness centrality.

As shown in the figure, degree centrality and betweenness centrality are concentrated near zero for many nodes and do not clearly separate normal and fraudulent nodes.
Closeness centrality shows a slight difference, but the two distributions still overlap substantially.
Therefore, simple structural features such as centrality measures do not provide sufficient discriminative information for telecommunications fraud detection.

Although Betti numbers are global topological features, they are too coarse to serve as discriminative features for this dataset.
For example, \(\beta_0\) mainly reflects the connectivity of the ego-graph and takes almost constant values in many cases.
Higher-order Betti numbers are often zero and therefore contain little information in this dataset.
Some intermediate-order quantities may show variability, but their distributions are sparse and strongly affected by outliers, making them difficult to use as smooth discriminative features.

This result suggests that purely topological invariants alone do not sufficiently represent the structural differences relevant to IRSF.
The key point is that Betti numbers correspond to the limiting case
\[
d\to\infty,
\]
and therefore discard finite-scale spectral information along the way.

\subsection{Laplacian Moments on Ego-Graphs}

While Betti numbers do not clearly reveal the difference between normal and fraudulent nodes, finite-power Laplacian moments retain not only zero eigenvalues but also nonzero low-eigenvalue components.
Therefore, they may capture mesoscale spectral structures that are lost in the Betti-number limit.

\begin{figure}[t]
\centering
\includegraphics[width=0.7\textwidth]{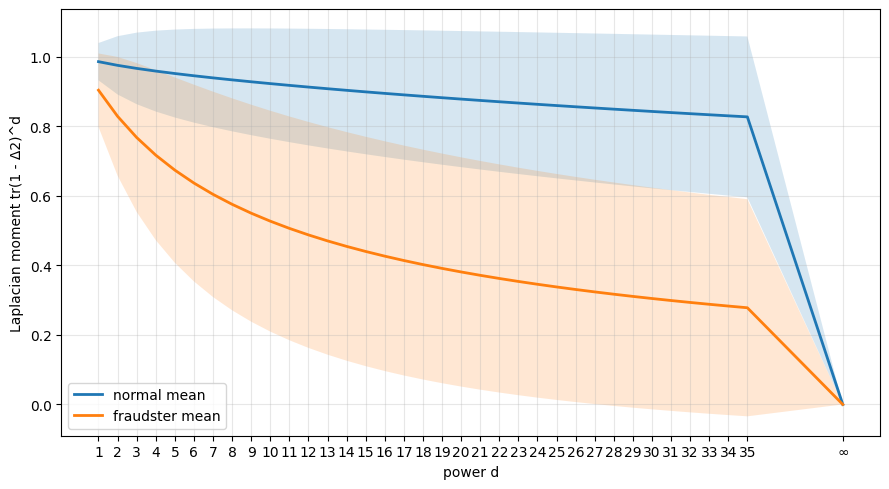}
\caption{
Laplacian moments for \(k=2\) on 2-hop ego-graphs.
Finite powers \(d\) reveal clear differences between normal and fraudulent nodes, while the difference is lost in the Betti-number limit \(d=\infty\).
}
\label{fig:lm_k2}
\end{figure}

\begin{figure}[t]
\centering
\includegraphics[width=0.7\textwidth]{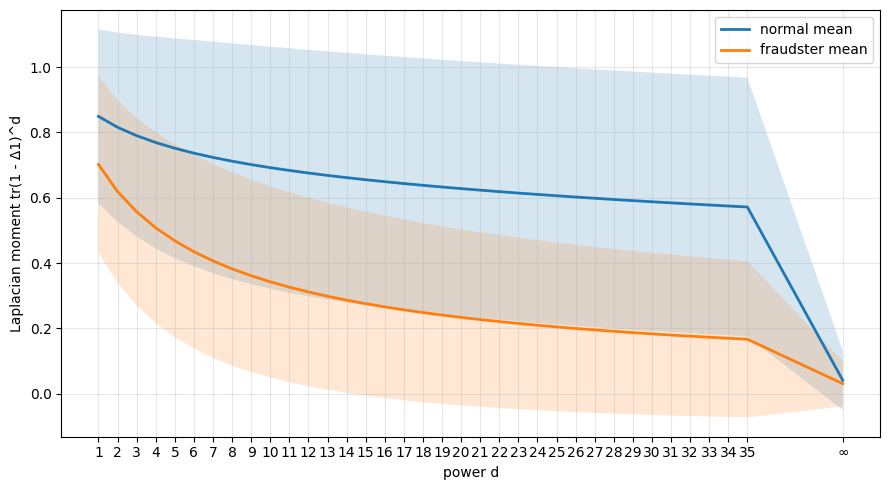}
\caption{
Laplacian moments for \(k=1\) on 2-hop ego-graphs.
The decay patterns differ between normal and fraudulent nodes over finite powers, reflecting mesoscale spectral differences in ego-graphs.
}
\label{fig:lm_k1}
\end{figure}

Figures~\ref{fig:lm_k2} and~\ref{fig:lm_k1} show Laplacian moments computed on randomly sampled 2-hop ego-graphs.
Figure~\ref{fig:lm_k2} shows the Laplacian moments for \(k=2\), and Figure~\ref{fig:lm_k1} shows those for \(k=1\).
In both cases, clear differences between the mean values of normal and fraudulent nodes appear for finite \(d\).
In particular, the Laplacian moments of fraudulent ego-graphs decay faster, indicating that they have different spectral structures from normal ego-graphs.

The finite-power moments shown in Figures~\ref{fig:lm_k2} and~\ref{fig:lm_k1} are computed using the same settings described in the previous subsection, namely 2-hop ego-graphs, simplicial orders \(k=1,2\), and powers \(d=1,\ldots,35\).
Each finite-power moment is obtained exactly from the eigenspectrum of the corresponding Hodge Laplacian.

In contrast, at \(d=\infty\), namely in the Betti-number limit, this difference is largely lost.
This supports the central claim of this work: Laplacian moments are not merely approximations to Betti numbers, but are useful mesoscale structural features precisely at finite powers.

This observation is consistent with the diffusion interpretation of Section~3.
In the telecommunications fraud detection data, traces of fraudulent behavior appear not as global topology itself, but as finite-scale spectral structure inside ego-graphs.

\subsection{Comparison of GNN Detection Performance}

We next evaluate the detection performance obtained by adding Laplacian-moment features to a GNN.
For each node \(v\), we compute
\[
\phi_v
=
\left\{
T_{k,v}^{(d)}
\right\}_{k,d},
\]
and concatenate it with the original node feature \(x_v\):
\[
\tilde{x}_v
=
x_v\oplus\phi_v.
\]
This augmented feature vector is used as the input to the GNN.
As a baseline, we train the same GNN without Laplacian-moment features.

We use GraphSAGE as the GNN model in this experiment.
For the baseline without Laplacian-moment features, the original 39-dimensional node feature vector is used as input.
For the model with LM features, the 39-dimensional original feature vector is concatenated with the 70 Laplacian-moment features and the two validity-mask features.
Therefore, the input dimensionality of the model with LM is 111.
In the implementation, the LM feature matrix is directly concatenated with the original node-feature matrix before being passed to the same GraphSAGE training pipeline.

The hidden dimension of GraphSAGE is set to 256, and the output dimension is set to one for binary classification.
The batch size is 1,024, the maximum number of training epochs is 500, and the learning rate is
\[
5\times10^{-4}.
\]
No class weighting is used.

For neighbor sampling, a two-layer GraphSAGE model is used.
During both training and evaluation, at most 100 neighbors are sampled at each layer, corresponding to the fan-out
\[
[100,100].
\]

The dataset is divided into 75\% training, 10\% validation, and 15\% test sets.
To account for randomness in training and evaluation, the experiment is repeated independently for ten random seeds,
\[
42,43,\ldots,51.
\]
For each run, the best checkpoint saved during training is used to evaluate performance on the test set.

The output logits of the binary classifier are converted to probabilities using the sigmoid function.
A node is classified as fraud when its predicted probability is greater than or equal to 0.5.

We evaluate performance using Macro AUC, Macro recall, Macro F1, and G-mean.
Since the fraud class is a minority class in IRSF detection, metrics that are robust to class imbalance are more informative than simple accuracy.

In the implementation, AUC is calculated as the ROC-AUC using the continuous prediction score for the positive class.
Macro recall and Macro F1 are computed by macro averaging over the two classes.
For G-mean, let TPR denote the true-positive rate for the fraud class and TNR denote the true-negative rate for the normal class.
We define
\[
\mathrm{G\text{-}mean}
=
\sqrt{\mathrm{TPR}\,\mathrm{TNR}}.
\]

Table~\ref{tab:irsf_results} shows the performance comparison at threshold \(0.5\).
The values in the table are reported as the mean and standard deviation over the ten random seeds.

\begin{table}[t]
\centering
\begin{tabular}{lcccc}
\hline
Model & Macro AUC & Macro recall & Macro F1 & G-mean \\
\hline
with LM
&
\(0.9243 \pm 0.0169\)
&
\(0.8449 \pm 0.0237\)
&
\(0.8415 \pm 0.0122\)
&
\(0.8327 \pm 0.0283\)
\\
without LM
&
\(0.9204 \pm 0.0169\)
&
\(0.8317 \pm 0.0219\)
&
\(0.8315 \pm 0.0101\)
&
\(0.8170 \pm 0.0275\)
\\
\hline
\end{tabular}
\caption{
Performance comparison of GNN models with and without Laplacian-moment features at threshold \(0.5\).
The values are the mean and standard deviation over ten random seeds.
Adding Laplacian moments improves all reported metrics.
}
\label{tab:irsf_results}
\end{table}

Adding Laplacian moments improves all reported metrics.
In particular, the improvements in Macro recall and G-mean indicate that more fraudulent nodes are correctly detected.
A two-sample \(t\)-test comparing the recall values obtained over the ten random seeds gives
\[
p=0.026,
\]
indicating that the improvement is statistically significant.

\subsection{Precision--Recall Analysis and Practical Implications}

In fraud detection, performance at a fixed threshold of \(0.5\) is not the only relevant criterion.
In practical operations, it is important to maintain high recall under operational precision constraints.
High precision is required to suppress false positives, and improving recall under such constraints means that more fraudulent cases can be detected in practice without substantially increasing the burden of false alarms.

\begin{figure}[t]
\centering
\includegraphics[width=0.5\textwidth]{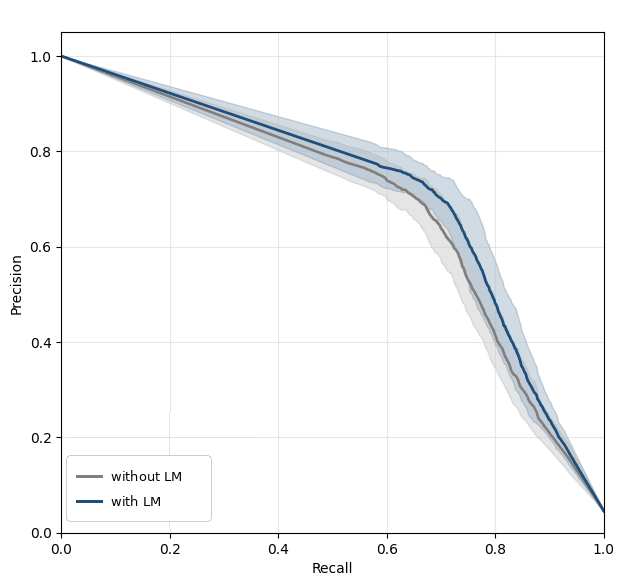}
\caption{
Precision--Recall curves with and without Laplacian-moment features.
The curves represent the mean over ten random seeds, and the shaded regions represent \(\pm 1\) standard deviation.
The model with LM achieves higher recall than the baseline in multiple precision regimes.
}
\label{fig:pr_curve}
\end{figure}

Figure~\ref{fig:pr_curve} shows the Precision--Recall curves with and without Laplacian-moment features.
The model with LM outperforms the model without LM, especially in the medium-to-high precision region.
This indicates that Laplacian-moment features improve fraud detection performance in operationally relevant regimes where false positives must be controlled.

The Precision--Recall analysis uses the same ten runs described in the previous subsection.
For each run, the best checkpoint is applied to the test set to obtain the prediction scores, from which an individual Precision--Recall curve is computed.

To aggregate the curves across different runs, we define a common recall grid consisting of 501 equally spaced points between 0 and 1.
The precision values of each run are interpolated onto this common recall grid.
At each grid point, the mean and standard deviation of precision over the ten runs are then calculated.
The solid curves in Figure~\ref{fig:pr_curve} represent the mean values.
When a shaded band is shown, it represents the mean plus or minus one standard deviation across the ten runs.

\section{Summary and Discussion}

The Laplacian moment considered in this work is defined as
\[
T_k^{(d)}
=
\frac{1}{\dim C_k}
\operatorname{Tr}(I-\Delta_k)^d,
\]
where \(k\) controls the dimension of the structure being observed and
\(d\) controls the observation scale. In the limit \(d\to\infty\),
the Laplacian moment converges to the normalized Betti number, whereas
for finite \(d\), nonzero low-eigenvalue components are retained.
Therefore, finite-power Laplacian moments can represent finite-scale
structural information that is lost in purely global topological
invariants. This is the central perspective on Laplacian moments in
this work.

We also proposed a framework in which Laplacian moments are computed on
node-centered ego-graphs for multiple values of \(k\) and \(d\), and
the resulting features are appended to the original node features.
This allows higher-order and multiscale structural information to be
incorporated into standard GNNs without modifying their underlying
message-passing architectures.

The results of this work support viewing Laplacian moments not merely
as approximations to Betti numbers, but as spectral-topological
features with independent value at finite scales. At the same time,
the present work does not demonstrate quantum advantage itself. In the
regimes considered here, the relevant Laplacian moments can still be
evaluated using classical computation, and the role of quantum
computation should therefore be investigated in higher-order,
higher-power, and larger-scale settings.

Future work should clarify which types of tasks and data structures
benefit most from Laplacian-moment features, and which ranges of \(k\)
and \(d\) contribute most effectively to learning performance. It is
also important to evaluate the trade-off between the computational cost
of feature generation and the resulting performance improvement, and
to identify regimes in which quantum computation provides a practical
advantage.

Overall, Laplacian moments can be regarded as general
spectral-topological features that represent finite-scale structure
between local graph information and global topology. They provide a
way to complement current classical graph-learning methods while also
offering a possible path toward future quantum-generated structural
features.

\bibliographystyle{siamplain}
\bibliography{ref}


\clearpage
\begingroup

\setcounter{section}{0}
\setcounter{equation}{0}
\setcounter{figure}{0}
\setcounter{table}{0}

\renewcommand{\thesection}{SM\arabic{section}}
\renewcommand{\theequation}{SM\arabic{equation}}
\renewcommand{\thefigure}{SM\arabic{figure}}
\renewcommand{\thetable}{SM\arabic{table}}

\def\maketitle{%
  \begin{center}
    {\large\bfseries
    Supplementary Materials:
    Laplacian Moment Features for Graph Neural Networks
    with Applications to Telecommunications Fraud Detection
    \par}
  \end{center}
  \vspace{1em}
}

\maketitle

The synthetic experiment in Section 4.3 demonstrates that Laplacian-moment features can distinguish graph structures that are indistinguishable by standard message-passing GNNs. In this supplementary material, we extend the construction to investigate how discriminative structural information can be shifted toward higher simplicial dimensions. We consider two graph families: iterated suspensions and complete multipartite constructions. These families provide complementary perspectives on the behavior of Laplacian moments as structural complexity increases, particularly the suppression of low-order spectral differences and the preservation of higher-order topological information.

\section{Higher-Order Structures via Iterated Suspension}
\label{sec:sm:suspension}

Let \(\Sigma^{s}\) denote \(s\)-fold suspension of a graph: at each step join the
graph with \(S^0\) (two mutually non-adjacent apex vertices, joined to every vertex
present so far). Each suspension relocates the class difference one order higher
--- the suspension isomorphism
\(\widetilde H_n(\Sigma X) \cong \widetilde H_{n-1}(X)\) --- so the two classes of
Section~4.3 stay alike at every lower order while their difference sits at order
\(1+s\). The residual finite-power shadow of that difference leaks into the
\(k = 1\) channel, where it is exactly
\[
\Delta T_1^{(1)}(\Sigma^{s}\! A,\Sigma^{s}\! B)
\;=\; \frac{3\,\Delta_{\!\triangle}}{n(s)\,\dim C_1(s)}\;=\;
\frac{6}{(2s+6)(2s^2+10s+9)}\;,
\]
where \(s\) is the number of suspensions, \(\Delta_{\!\triangle}\) the
suspension-invariant triangle deficit between the cores, and \(\dim C_1(s) = 2s^2 +
10s + 9\) the exact \(1\)-simplex count --- an identity one line away from the
classical \(\operatorname{tr}L_1 = 2\,\dim C_1 + 3\,\#\triangle\), verified against
direct diagonalisation to \(7\) digits at every \(s \le 12\) and equal to the
maximal class difference over all powers \(d = 1, \ldots, 20\) at every \(s \ge 2\)
tested.

\medskip
\noindent\textbf{Result (decay law).}
\[
\Bigl|\Delta T_1^{(1)}(\Sigma^{s}\! A,\Sigma^{s}\! B)\Bigr| \;\sim\;
\frac{3\,\Delta_{\!\triangle}}{4\,s^{3}} \;=\; \tfrac{3}{2}\, s^{-3}\;,
\qquad (s \to \infty)\;,
\]
convergence ballistic in \(s\). (Numerically one sees \(2.2 \times 10^{-1}\) at
\(s = 0\) down to $4.8 \times 10^{-4}$ at $s = 12$.)

\medskip
\noindent\textbf{Proof.} By the normalization of Section~2,
\(T_1^{(1)} = 1 - \operatorname{tr}L_1/(n\,\dim C_1)\), and the classical
combinatorial identity \(\operatorname{tr}L_1 = 2\,\dim C_1 + 3\,\#\triangle\) (the
\(2\) counts the two boundary facets of each edge, the \(3\) the three facets of a
triangle) turns the difference of the two classes into
\(3\,\Delta_{\!\triangle}/(n\,\dim C_1)\), where
\(\Delta_{\!\triangle} = \#\triangle(A) - \#\triangle(B) = 2\) is the triangle
deficit. Suspension is class-symmetric --- \(\Delta_{\!\triangle}\) counts triangles
in the cores and is invariant under adding apices --- while the exact
\(1\)-simplex count is the decomposition
\[
\dim C_1(s) \;=\; \underbrace{9}_{\text{core edges}}
\;+\; \underbrace{2s \cdot 6}_{\text{apex--core}}
\;+\; \underbrace{2s(s-1)}_{\text{inter-apex}}
\;=\; 2s^2 + 10s + 9\;,
\]
and likewise \(n(s) = 6 + 2s\). Substituting the two exact counts closes the
identity; the asymptotic constant follows from \(6/((2s)(2s^2)) =
\tfrac{3}{2}\,s^{-3}\). The closed form is verified against direct diagonalisation
to \(7\) digits at every \(s \le 12\), and equals the maximal class difference over
all powers \(d = 1, \ldots, 20\) at every \(s \ge 2\) tested. \(\;\square\)

\medskip
\noindent\textbf{Corollary (arbitrarily shallow low-order shadow).} The residual
low-order finite-power shadow closes at rate exactly \(s^{-3}\): it can be driven
arbitrarily close to zero as the construction deepens, while the distinguishing
content sits at order exactly \(1 + s\). Thus the motivating sentence of
Section~4.3 is precisely the claim: high-order and high-power Laplacian moments
become \emph{essential} because the construction can move valuable information
into an arbitrary Laplacian order of high power while the two classes stay alike
at every lower order --- the same pairs are therefore indistinguishable at
low-order content alone, while any moments deep enough resolve the difference.
Since this regime can become difficult for classical computation, it is also naturally connected to the future value of quantum computation.

\section{Complete Multipartite Graph Families}
\label{sec:sm:multipartite}

The synthetic pair of this section is the lowest member of a family that, at
growing parameters, places the class difference at an arbitrarily high order while
keeping the \emph{normalised} Betti number of the informative class bounded away
from zero. Writing the number of parts as $\kp$ and the vertices per part as $m$
(so $n=\kp m$), the two motifs are the complements of the
($1$-WL-indistinguishable) \S4.3 pair --- a circulant versus $\kp$
disjoint $m$-cliques:
\[
A = \overline{\operatorname{Circulant}\!\bigl(n;\{\pm1,\dots,\pm\tfrac{m-1}{2}\}\bigr)},
\qquad
B = \overline{\kp\,K_m} = K_{m,\dots,m},
\]
so that $\kp = 2$, $m = 3$ recovers the prism versus $K_{3,3}$ used here. Both
motifs are $m(\kp-1)$-regular on $\kp m$ vertices and are therefore
$1$-WL-indistinguishable (colour refinement cannot split a regular graph).

\medskip
\noindent\textbf{Result 1 (exponentially many holes).} The clique
complex of \(B\) is the join of \(\kp\) discrete \(m\)-point sets; since
\(S^a * S^b = S^{a+b+1}\) and a discrete \(m\)-point set is \(\bigvee_{m-1} S^0\),
\begin{align}
K_{m,\dots,m} \;\simeq\; \bigvee_{(m-1)^{\kp}} S^{\,\kp-1},
\qquad
&\beta_{\kp-1}(B) = (m-1)^{\kp},\quad \beta_j(B) = 0 \ (j \neq 0,\ \kp-1),\\
&\dim C_{\kp-1}(B) = m^{\kp} .
\end{align}
This construction shows that the number of top-dimensional holes grows exponentially with the number of parts. Specifically, for parts of size \(m\), the Betti number is exactly \((m-1)^{k_p}\), which becomes \(2^{k_p}\) when \(m=3\).

\medskip
\noindent\textbf{Result 2 (the normalised Betti number does not vanish).}
\[
\bar\beta_{\kp-1}(B) \;=\; \frac{\beta_{\kp-1}(B)}{\dim C_{\kp-1}(B)}
\;=\; \Bigl(1-\tfrac{1}{m}\Bigr)^{\kp} \;\ge\; e^{-\kp/(m-1)} .
\]
Along \(\kp \asymp m\) this is \(\Theta(1)\): with \(\kp = m\) it tends to
\(e^{-1} \approx 0.368\) (values \(0.296\), \(0.328\), \(0.344\) at
\(\kp = m = 3,5,8\)). The normalised Betti number --- the object whose additive
approximation carries the complexity-theoretic statement of Section~2.2 --- is thus
bounded below. By contrast, under iterated suspension the top-dimensional simplex
count grows geometrically (\(\dim C_{1+s}(\Sigma^{s}\cdot) = 2^{s}(9+s)\) resp.\
\(2^{s}\!\cdot\!9\), verified \(s \le 6\)) while the distinguishing class is merely
relocated, so the corresponding normalised Betti number falls as
\(\Theta(2^{-s})\). The partite family is the preferred scaling knob because it
removes exactly this exponential normalisation loss, whereas suspension keeps the
raw invariants but collapses their normalised form.

\medskip
\noindent\textbf{Result 3 (the distinguishing content sits at order \(\kp-1\)).} The
two classes are provably separated already by the \emph{first} power of the
order-\((\kp-1)\) channel, from simplex counts alone. By Result~1 the informative
class has no simplices above dimension \(\kp-1\), so \(|C_{\kp}(B)| = 0\); the
circulant-complement class \(A\), by contrast, does contain \(\kp\)-cliques --- for
instance \(\{0, m, 2m, \dots, (\kp-1)m\}\) is a set of \(\kp\) vertices at pairwise
cyclic distance \(\ge m > \tfrac{m-1}{2}\), hence a \(\kp\)-clique of \(A\). With
the Section~2 normalisation this gives the exact pair
\[
T_{\kp-1}^{(1)}(B) \;=\; 1 - \frac{\kp}{\kp m} \;=\; \frac{m-1}{m},
\qquad
T_{\kp-1}^{(1)}(A) \;=\; \frac{m-1}{m} \;-\;
\frac{(\kp+1)\,|C_{\kp}(A)|}{\kp m\,|C_{\kp-1}(A)|}
\;<\; \frac{m-1}{m},
\]
so the two classes are separated at order \(\kp-1\) with a strictly positive
difference, at the lowest power. (Numerically, \((\kp,m) = (4,3)\):
\(T_3^{(1)}(B) = 2/3\) versus \(T_3^{(1)}(A) = 0.52381\).)

\medskip
\noindent\textbf{Result 4 (the low-order, low-power class difference is
suppressed).} The two motifs share \(|C_0|\) and \(|C_1|\) (same size, same
degree), so the order-$0$ difference at powers $d=1,2$ is exactly $0$, and the
first nonzero value is at $d=3$ with the exact closed form
\[
\Delta T_0^{(3)}
=\frac{6\,\Delta\#\triangle}{n^{4}}
=\frac{2}{27\,\kp^{3}}
\qquad (m=3),
\]
i.e.\ \(\Theta(\kp^{-3})\), suppressed polynomially as the family grows (verified:
\(\Delta T_0^{(3)}\cdot\kp^{3}\) constant for \(\kp=2,\dots,10\)). At order $1$ the
first moment differs by \(|\Delta T_1^{(1)}|=2/(9\kp(\kp-1))=\Theta(\kp^{-1})\)
(\(5/9\) vs \(2/3\) at \((2,3)\)). The distinguishing content lives at order
\(\kp-1\) (Result~3), while the lower-order, lower-power differences are suppressed
as the family grows --- the ``high-order and high-power become essential'' regime.

\endgroup


\end{document}